\documentclass[conference]{IEEEtran}
\IEEEoverridecommandlockouts
\usepackage{cite}
\usepackage{amsmath,amssymb,amsfonts}
\usepackage{algorithmic}
\usepackage{graphicx}
\usepackage{textcomp}
\usepackage{xcolor}
\usepackage{amssymb}
\usepackage{siunitx}
\usepackage{booktabs}
\usepackage{gensymb}
\usepackage{empheq}
\usepackage[a4paper, total={184mm,239mm}]{geometry}
\def\BibTeX{{\rm B\kern-.05em{\sc i\kern-.025em b}\kern-.08em
    T\kern-.1667em\lower.7ex\hbox{E}\kern-.125emX}}

\begin{document}

\title{\emph{HyperBeam}: Codebook-based beamforming\\for NextG networks\\

% \thanks{}
}

\author{
Drake Lovelady\textsuperscript{1}, Zaid Aljerme\textsuperscript{2}, Benjamin Scott\textsuperscript{1,3}, Tajana Rosing\textsuperscript{3} and Flavio Ponzina\textsuperscript{1}\\
\textsuperscript{1}San Diego State University, \textsuperscript{2}Oregon State University, \textsuperscript{3}UC San Diego
}

\maketitle 

\begin{abstract}
Beamforming is a key control function in NextG terrestrial and non-terrestrial networks, but existing neural beam-management methods can be costly for edge and on-board platforms due to their latency, memory traffic, and inference-energy demands. This paper presents \emph{HyperBeam}, a Hyperdimensional Computing (HDC) framework for digital codebook-based beamforming. \emph{HyperBeam} encodes radar, channel, or communication features into high-dimensional vectors using Fourier feature encoding, learns beam-class prototypes, and performs beam selection through associative search over the learned codebook representations. We evaluate \emph{HyperBeam} on terrestrial 6G and satellite beamforming datasets and compare it against MLP, CNN, LSTM, and transformer-based baselines. Experimental results on three datasets show that \emph{HyperBeam} achieves an average top-1 accuracy within 2\% of the strongest deep-learning baseline while improving average top-5 accuracy by more than 1\%, requiring only 132~KB and improving CPU/GPU beam-decision latency by 28--2,465$\times$. Despite occasional beam-index errors, \emph{HyperBeam} incurs only 0.097~b/s/Hz average rate loss, in line with the strongest neural baselines.
We further demonstrate the accelerator compatibility of \emph{HyperBeam} by mapping its complete inference graph to the Qualcomm Snapdragon X Elite Hexagon NPU through ONNX/QNN, achieving 53~µs inference latency without CPU fallback. These results demonstrate that the regular vector operations underlying HDC are well suited to commercial inference-oriented accelerators for real-time edge beamforming.

\end{abstract}


\section{Introduction}
Beamforming is a core control function in emerging 5G-Advanced and 6G radio access networks, spanning terrestrial mmWave/sub-THz systems, cell-free massive MIMO, integrated sensing and communication, reconfigurable intelligent surfaces, and non-terrestrial networks (NTNs)~\cite{roy2023going}. These platforms must support high mobility, low latency, energy efficiency, and ubiquitous coverage. NTNs further extend this vision through LEO constellations, regenerative payloads, inter-satellite links, and satellite edge processing~\cite{ammar2024depth,9349624}, consistent with 3GPP NTN support and IMT-2030 requirements for ubiquitous connectivity, AI-native communication, integrated sensing, and real-time response~\cite{3gpp_ntn_overview,itu_imt2030}. As a result, beamforming is increasingly an edge inference and control problem operating under dynamic channels, mobility, traffic demand, and hardware constraints.
Existing beam-management methods include deterministic optimization~\cite{feng2023deterministic}, codebook-based beam selection~\cite{ji2025reconfigurable}, beam hopping~\cite{meng2025joint}, and machine learning~\cite{polese2021deepbeam}. Narrow beams compensate for high path loss but increase training overhead, blockage sensitivity, and alignment frequency, while massive MIMO and satellite NTNs must also account for interference, power allocation, and rapidly changing service footprints. Beam-hopping strategies are further coupled with constellation sizing and resource allocation~\cite{martinez2025beam_hopping}. As system scale increases, online beam management therefore becomes a limiting factor for edge deployment.
Deep learning has been explored for beam prediction, selection, and alignment. DeepBeam~\cite{polese2021deepbeam}, for example, predicts beam identity from received mmWave waveforms and achieves up to 77\% accuracy for 24-beam codebooks with up to $7\times$ lower latency than an initial 5G NR beam sweep. Related approaches reduce training overhead and support low-latency beam management in highly mobile mmWave systems~\cite{alkhateeb2018deep_learning_beamforming,myers2019deep_learning_beam_alignment,ma2021deep_learning_beam_management}, with similar techniques considered for NTN beam selection and on-board decision-making.
However, neural beam-management pipelines introduce computation, memory traffic, and parameter-storage costs that can exceed the latency, power, and thermal budgets of edge and on-board platforms~\cite{itu_imt2030}. Reliability is also critical in harsh environments, where bit-level faults can corrupt model parameters and mitigation through ECC, redundancy, or hardened technology increases area, power, and cost.

This paper proposes \emph{HyperBeam}, an edge-efficient HDC framework for digital codebook-based beamforming. Instead of dense neural inference, \emph{HyperBeam} encodes radar, channel, and communication states into high-dimensional vectors and performs beam selection through associative search over learned prototypes, preserving the practical codebook abstraction while enabling efficient execution on commercial hardware.
This work makes the following contributions:
\begin{itemize}
\item We formulate codebook-based beamforming as an associative-retrieval problem, representing each codebook entry by a learned high-dimensional beam prototype.
\item We use Fourier feature encoding to expose nonlinear relationships between radar/channel observations and beam-codebook indices.
\item We represent \emph{HyperBeam} inference as a static graph of NPU-friendly vector operations and deploy the complete beam-selection pipeline on a commercial Qualcomm Hexagon NPU without CPU fallback.
\item We evaluate \emph{HyperBeam} across terrestrial and satellite beamforming datasets, showing accuracy comparable to strong neural baselines with substantially lower latency, memory footprint, and energy cost.
\end{itemize}

\section{Background and Related Work}

\subsection{Multibeam satellite systems}

Multibeam satellite systems use spatially selective transmission to cover a service area with multiple narrow spot beams~\cite{kim2025multibeam}. Compared with wide-beam architectures, they provide higher antenna gain, enable frequency reuse across separated beams, and increase aggregate system capacity. Beamforming configures the antenna weights to shape the radiation pattern, direct energy toward intended regions, and reduce interference toward neighboring beams or users sharing the same spectrum. In practical payloads, beamforming is implemented according to the antenna architecture and payload flexibility. Conventional transparent payloads often use fixed or semi-fixed analog beamforming networks based on feed arrays, reflectors, phase shifters, or beam-forming networks~\cite{shi2023angle}. These solutions offer hardware simplicity, predictable coverage, and limited onboard processing. More flexible payloads use digital or hybrid beamforming to support beam reconfiguration, adaptive power allocation, and interference management, but at the cost of higher calibration, processing, power, and hardware requirements~\cite{momani2025beam}. Codebook-based beamforming provides a practical compromise between fixed beams and fully adaptive beamforming. Instead of computing unconstrained beamformers for each channel realization, the system selects beamforming vectors from a finite, predefined codebook, where each codeword corresponds to a specific antenna weight configuration and spatial response~\cite{palacios2022dynamic}. This reduces implementation complexity and signaling overhead, since beam choices can be represented by compact indices. It also provides predictable and repeatable radiation patterns, simplifying coverage planning, interference coordination, and payload calibration. By designing codebooks around the satellite antenna geometry and service-area layout, multibeam systems can support flexible beam selection while preserving the simplicity of predefined beam patterns.

\subsection{Hyperdimensional Computing}
Hyperdimensional Computing (HDC) represents information using high-dimensional vectors, or hypervectors, and performs learning and inference through highly parallel operations. Due to its noise tolerance and simple computational primitives, HDC has been applied to a broad range of tasks~\cite{ponzina2024glucosehd, kim2018efficient, imani2018hdna} and can provide high performance and energy efficiency when accelerated on vector units or in-memory arrays~\cite{karunaratne2020memory}.
An HDC pipeline first encodes input data from a low-dimensional space $\mathbb{R}^{m}$ into a high-dimensional space $\mathbb{R}^{d}$. Several encoding methods have been proposed, including projection, ID-level, and $n$-gram encoding, depending on the structure of the input data. Once encoded, hypervectors are manipulated using a small set of operations: binding ($\otimes$), which associates nearly orthogonal vectors; bundling ($\oplus$), which aggregates related hypervectors into a shared representation; permutation ($\rho$), which is commonly used to encode order or temporal structure; and similarity search, which is used for classification inference~\cite{thomas2021theoretical}.
Training an HDC classifier typically follows the OnlineHD formulation~\cite{hernandez2021onlinehd}. Samples from the same class are bundled to form a class hypervector, and iterative updates refine these class representations by adding correctly associated samples and subtracting samples from misclassified classes. During inference, a query hypervector is compared against the stored class hypervectors, and the class with the highest similarity is returned as the prediction.

\subsection{Related Work}

Neural networks have been widely explored for codebook-based beamforming to reduce exhaustive beam sweeping in mmWave and emerging 6G systems. Deep models can predict coordinated beamforming vectors from omni or quasi-omni pilot signatures with reduced training overhead~\cite{alkhateeb2018deep_learning_beamforming}, while sub-6~GHz-aided methods use lower-frequency observations to predict mmWave beam indices or blockage states~\cite{9121328,sim2020deep}. These approaches reduce initial-access latency but rely on auxiliary measurements and may generalize poorly across deployments and propagation conditions.

Other works reduce codebook search using partial beam measurements. DeepIA~\cite{cousik2021fast} infers the best receive beam from RSS values, while related methods combine limited measurements or wide-beam training with CNN/LSTM models to infer and track narrow beams~\cite{echigo2021deep, ma2021deep}. DeepBeam~\cite{polese2021deepbeam} classifies beam identity directly from mmWave waveforms. However, these methods still require probing, waveform acquisition, auxiliary measurements, or millisecond-scale decision pipelines that can consume a significant fraction of the IMT-2030 0.1--1 ms latency target~\cite{series2015imt}. Learned-codebook approaches instead optimize probing or beamforming codebooks~\cite{heng2022learning} using neural or reinforcement-learning methods~\cite{alrabeiah2022neural, zhang2021reinforcement}, but are often site-specific and costly to update.

In contrast, \emph{HyperBeam} targets the computing substrate for beam inference. It uses HDC to encode radiofrequency states into high-dimensional hypervectors and selects beams through associative search, providing a memory-centric and error-tolerant approach well suited to constrained edge and satellite on-board platforms.

% \vspace{-0.3cm}

\section{HyperBeam}\label{sec:beamforming}

This paper introduces \emph{HyperBeam}, an HDC-based framework for digital codebook-based beamforming in NextG terrestrial and non-terrestrial networks. \emph{HyperBeam} targets the intersection of beamforming and edge intelligence: it preserves the practical structure of codebook-based antenna-array control, while replacing dense neural inference with high-dimensional encoding, prototype learning, and associative search. The distributed nature of these operations provides robustness to noise and memory faults, which is important for space deployments. The resulting computation is dominated by matrix-vector operations, vector accumulation, and similarity comparisons, which are well-matched to commercial hardware accelerators such as Neural Processing Units (NPUs).

% \vspace{-0.3cm}

\subsection{Motivation and overview}
% The proposed framework is motivated by three observations. First, codebook-based beamforming is naturally a classification problem: each beamforming vector in the codebook corresponds to a discrete beam index, and the objective is to select the index that best matches the current radar, channel, or communication state. Second, the relationship between these measurements and the optimal beam index is highly nonlinear because it depends on propagation geometry, channel phase, blockage, interference, mobility, antenna-array response, and, in satellite systems, the relative motion between terminals and payloads. Third, edge beamforming requires not only low-latency and energy-efficient inference, but also robustness to noise and hardware faults. This is particularly important for space platforms, where radiation-induced single-event upsets (SEUs) can corrupt stored model parameters. Conventional CNN, LSTM, and transformer-based beam predictors can achieve high accuracy, but they rely on dense arithmetic and hierarchical parameterized representations. As a result, bit flips in highly reused weights or early layers can propagate through the network and substantially alter the final beam decision. Their training also requires backpropagation and memory-intensive parameter updates, which are difficult to support on power-constrained radio and satellite processors. 
The framework is motivated by three observations. First, codebook-based beamforming is naturally a classification problem, where each codeword corresponds to a discrete beam index selected from the current radar, channel, or communication state. Second, this mapping is highly nonlinear due to propagation geometry, channel phase, blockage, interference, mobility, antenna response, and, in satellite systems, relative terminal--payload motion. Third, edge beamforming must combine low-latency, energy-efficient inference with robustness to noise and hardware faults. This is especially important in space, where radiation-induced single-event upsets (SEUs) can corrupt stored model parameters. Conventional CNN, LSTM, and transformer predictors rely on dense, hierarchical parameterizations, so bit flips in highly reused or early-layer weights can propagate and alter the final decision. Their training also requires backpropagation and memory-intensive updates, which are costly for power-constrained radio and satellite processors.

\begin{figure}[tp]
  \centering
  \includegraphics[width=0.47\textwidth]{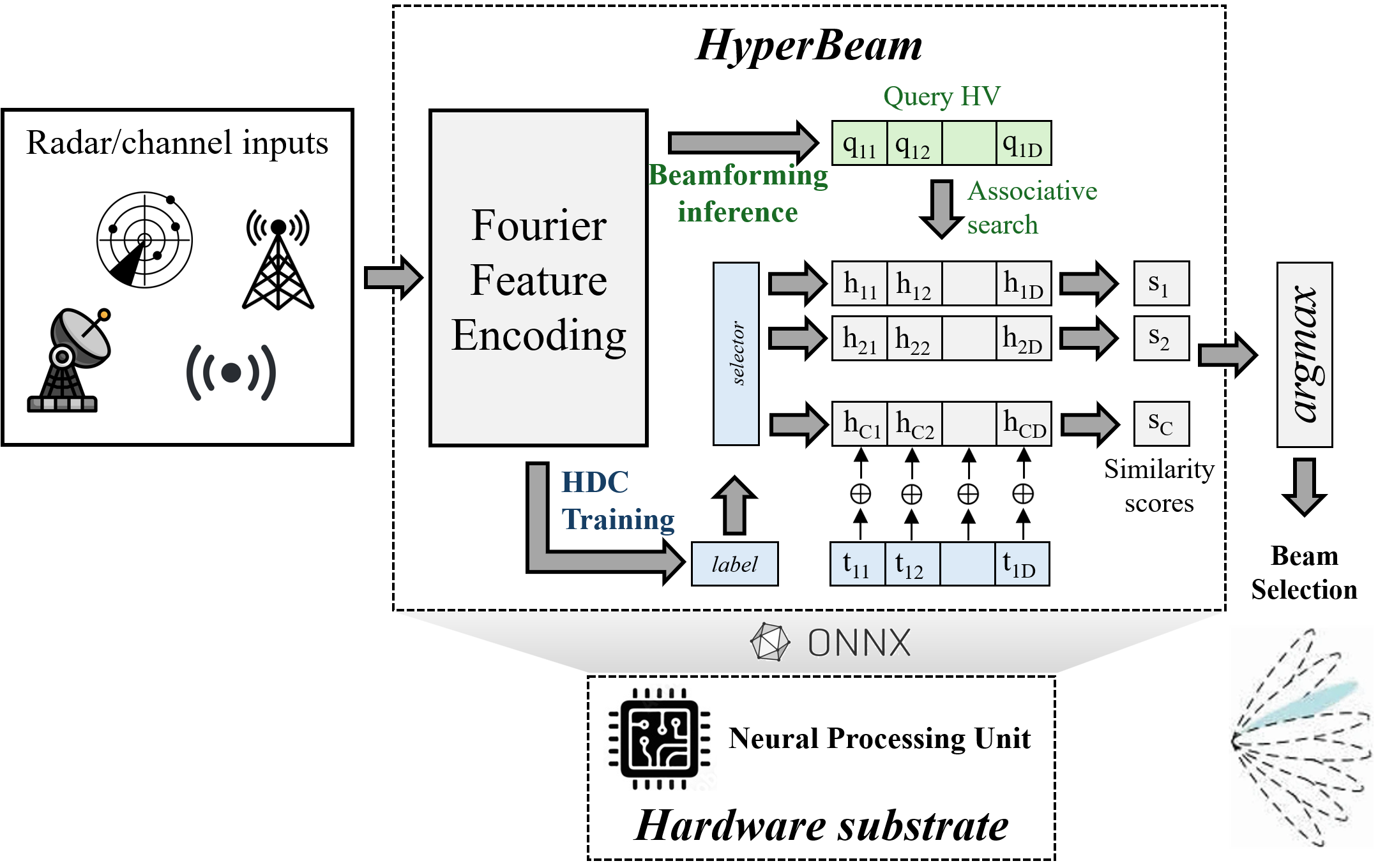}
  \vspace{-0.4cm}
  \caption{\emph{HyperBeam} pipeline for codebook-based beamforming. Radar, channel, or communication-state features are mapped to high-dimensional vectors using Fourier feature encoding. Prototype updates learn one beam prototype per codebook entry, and inference selects the beam index through associative search over stored prototypes.}
  \vspace{-0.4cm}
  \label{fig:framework}
\end{figure}

% \emph{HyperBeam} addresses these constraints by formulating beam selection as a high-dimensional associative search problem. Radar and channel/communication measurements are first mapped into high-dimensional hypervectors using Fourier feature encoding. During training, \emph{HyperBeam} learns one prototype hypervector for each beam in the codebook. During inference, a query hypervector is compared against all stored beam prototypes, and the beam associated with the most similar prototype is selected. Since the selected prototype directly corresponds to one codebook entry, the output of \emph{HyperBeam} is the codebook index of the beamforming vector to apply at the antenna array. Figure~\ref{fig:framework} summarizes the \emph{HyperBeam} pipeline. The framework consists of three main stages: Fourier feature encoding, prototype-based HDC training, and associative search for codebook-index beam selection. Unlike prior neural beam-management pipelines, the same computational structure can be used for both inference and lightweight model updates, enabling efficient deployment through ONNX Runtime on commercial NPUs.
\emph{HyperBeam} formulates beam selection as high-dimensional associative search. Radar and channel/communication measurements are encoded into hypervectors using Fourier features, and training learns one prototype per codebook beam. At inference, the query hypervector is compared with all prototypes and the most similar one selects the corresponding beam index. Figure~\ref{fig:framework} summarizes the three-stage pipeline: Fourier feature encoding, prototype-based HDC training, and associative beam selection. The same computational structure also supports lightweight model updates, enabling efficient deployment through ONNX Runtime on commercial NPUs.

% \vspace{-0.2cm}

\subsection{Fourier Feature Encoding for Radar and Channel States}

Let $\mathbf{x}\in\mathbb{R}^{m}$ denote the input feature vector describing the current wireless state. Depending on the dataset and deployment scenario, $\mathbf{x}$ may include radar measurements, channel features, received-signal information, communication-state variables, or satellite/terminal geometry. The goal is to map $\mathbf{x}$ to a beam index $y\in\{1,\ldots,C\}$, where $C$ is the codebook size and each class corresponds to one candidate beamforming vector.

A central challenge is that the mapping from $\mathbf{x}$ to $y$ is not linearly separable in general. In antenna-array beamforming, the best beam depends on the array response, the angular structure of the channel, multipath components, path loss, phase relationships, and interference. Small changes in user position or channel phase can shift the optimal beam to a neighboring codeword, while different physical conditions may still result in the same best beam. This behavior is especially pronounced in high-frequency terrestrial systems and LEO satellite systems, where mobility, Doppler, and rapidly changing link geometry create complex decision boundaries between beam regions.
For this reason, \emph{HyperBeam} does not directly encode the raw input vector using a purely linear projection into the HDC space, as is often done in prior HDC work. Instead, it implements Fourier Feature encoding, which maps the original measurements into a higher-dimensional representation: $\Phi(\mathbf{x}) = \left[ \cos(2\pi\mathbf{M}\mathbf{x}), \sin(2\pi\mathbf{M}\mathbf{x}) \right]$, where $\mathbf{M}\in\mathbb{R}^{D/2\times m}$ is a projection matrix and $\Phi(\mathbf{x})\in\mathbb{R}^{D}$ is the resulting high-dimensional hypervector. The sinusoidal transformation introduces nonlinear basis functions before HDC classification, allowing the encoded representation to capture higher-frequency variations in the radar/channel-to-beam mapping.

This design choice is important for beamforming. Codebook regions in the original feature space can be curved, fragmented, or locally overlapping because adjacent beams often have similar spatial responses. Hence, we adopt Fourier Feature encoding because the beam-selection problem has a known nonlinear dependence on geometry, phase, and propagation state, and Fourier features provide a compact and hardware-friendly way to expose such nonlinear structure before prototype learning. 
From an implementation perspective, Fourier feature encoding is also compatible with edge acceleration. The computation consists of a matrix-vector product followed by highly parallel element-wise sinusoidal operations. 

% \vspace{-0.2cm}

\subsection{Codebook-Based Beamforming as HDC Classification}

\emph{HyperBeam} assumes a predefined digital beamforming codebook 
$\mathcal{B}=\{\mathbf{v}_{1},\mathbf{v}_{2},\ldots,\mathbf{v}_{C}\}$, 
where $\mathbf{v}_{i}$ is the $i$-th beamforming vector. Such codebooks are commonly used in beam management and satellite beamforming because they can be generated from antenna-array geometry by sampling steering directions and computing the corresponding array responses. Each codeword specifies an antenna-weight configuration and spatial response, reducing beamforming to selecting the codebook entry that maximizes link quality for the current wireless state. The selected beam is represented by a compact index, while the corresponding antenna weights are retrieved from a fixed table.
\emph{HyperBeam} preserves this abstraction but learns a high dimensional representation for each beam index instead of learning beamforming weights directly. Each beam $i$ is associated with a prototype hypervector $\mathbf{P}_{i}$ that summarizes encoded training samples whose optimal beam is $i$. The set of prototypes $\mathcal{P}=\{\mathbf{P}_{1},\mathbf{P}_{2},\ldots,\mathbf{P}_{C}\}$ forms an associative memory over the codebook. During inference, an input $\mathbf{x}$ is encoded as $\mathbf{q}=\Phi(\mathbf{x})$ and compared against all beam prototypes:
$s_{i} = \mathrm{\delta}(\mathbf{q},\mathbf{P}_{i})$, $i=1,\ldots,C$,
where $\mathrm{\delta}(\cdot)$ denotes cosine or dot-product similarity. The selected index is $\hat{y}=\arg\max_{i}s_{i}$, and the corresponding beamforming vector $\mathbf{v}_{\hat{y}}$ is retrieved and applied to the antenna array.

This inference mechanism provides a ranked interpretation of the beam codebook. Neural beam predictors trained with cross-entropy loss typically emphasize the single ground-truth label, which can be restrictive because neighboring beams may correspond to similar angular sectors and multiple beams can provide comparable link quality under noise, blockage, or partial channel observability. In contrast, \emph{HyperBeam} compares the query against prototypes learned from groups of similar wireless states, producing similarity scores $s_{1},\ldots,s_{C}$ over all codebook entries. The top-ranked candidates can therefore support refinement, fallback, beam tracking, or hybrid search. Thus, even when the top-1 prediction differs from the labeled optimum, the correct or near-optimal beam may remain among the highest-similarity candidates, reducing the need for exhaustive beam sweeping.

\subsection{NPU Mapping for Edge Beamforming}

A key contribution of \emph{HyperBeam} is its ability to map the complete beam-selection pipeline to commercial NPU hardware using standard deployment tools. The inference graph consists of Fourier feature projection, element-wise sinusoidal operations, and similarity search over stored beam prototypes. These operations are represented as a static ONNX graph and executed through the Qualcomm QNN backend. In our implementation, the complete batch-1 inference graph is mapped to the Qualcomm Hexagon NPU without splitting beam selection between the CPU and accelerator.

The NPU deployment is separate from the controlled comparison against the neural baselines, which is performed on common CPU and GPU platforms using the same ONNX Runtime flow. Instead, the NPU experiment evaluates the suitability of \emph{HyperBeam} for inference-oriented edge accelerators. Its shallow and regular graph of matrix-vector, element-wise, and similarity operations can be directly represented with standard ONNX operators and mapped as a complete graph to the NPU, making it attractive for power- and thermally-constrained edge and on-board systems.
\emph{HyperBeam} also supports lightweight on-device adaptation: prototype updates require only encoding, similarity evaluation, and vector addition/subtraction, without backpropagation, optimizer state, or activation storage. Although this work benchmarks NPU inference only, the simplicity of these updates makes accelerator-based adaptation a promising direction for future work.

\section{Results}\label{sec:results}

\subsection{Experimental Setup}

\textbf{Datasets.}
We evaluate \emph{HyperBeam} on DeepSense~\cite{DeepSense} for terrestrial 6G experiments and on the Beamforming Matrix for Satellite Communications (BMSC)~\cite{vasquez2023flexible} and LEO Satellite Channels (LEO)~\cite{alsenwi2023cvar} datasets for satellite beamforming. For datasets without supervised beam labels, we generate finite-codebook targets from the available beamforming-output and gain information. In BMSC, each complex beamforming matrix is converted into a real-valued vector by concatenating its flattened real and imaginary components. Training vectors are standardized, and K-Means is fit only on the training split, with $K$ equal to the desired codebook size. The resulting centroids define a data-driven codebook; validation and test samples are labeled by the nearest training-set centroid. These codebook indices are used as targets for both \emph{HyperBeam} and all baselines, ensuring a common finite-codebook prediction task.

\textbf{Baselines.}
We compare against neural beamforming, beam-prediction, and channel-estimation models: SLAB~\cite{ortiz2024harnessing}, DeepIA~\cite{cousik2021fast}, mmWaveNet~\cite{alkhateeb2018deep_learning_beamforming}, DeepBeam~\cite{polese2021deepbeam}, CBTLSTM~\cite{ma2021deep}, and CaFormer~\cite{yeo2026deep}. For each baseline, the input layer is adapted to the feature dimension of each dataset, while the remaining architecture uses the corresponding reference design. A random predictor is included in the beamforming-gain experiments as a reference baseline for quantifying the improvement achieved by each method.

\textbf{Metrics.}
Beam-selection quality is evaluated using top-1 and top-5 codebook-index accuracy. Top-1 accuracy measures whether the predicted beam matches the target label, while top-5 accuracy measures whether the target appears among the five highest-ranked candidates, which is useful for refinement, fallback, or hybrid beam search. We also report model memory, per-sample latency, batched throughput, and estimated energy cost. In addition to classification accuracy, we quantify the physical impact of beam-selection errors using achievable spectral-efficiency loss.

\textbf{Beamforming gain measurements.} We quantify the physical impact of beam-selection errors through the corresponding loss in achievable spectral efficiency. For each user/channel realization, we evaluate the beamforming gain of all codebook entries and define the ground-truth beam \(i\) as the one providing the maximum gain. The achievable rate for beam \(j\) is computed as $ R_j=\log_2\!\left(1+\rho G_j\right),$ where \(G_j\) is the effective beamforming gain and \(\rho\) is the transmit SNR, set to 10~dB in our experiments. We then construct a rate-loss matrix whose entry \(M_{i,j}\) is the average \(R_i-R_j\) over samples for which beam \(i\) is optimal. Thus, a correct prediction has zero loss, while an incorrect prediction is penalized according to the actual reduction in received beamforming gain (and therefore spectral efficiency) caused by selecting beam \(j\) instead of the physically optimal beam \(i\).

\textbf{Hardware, software, and measurement protocol.}
% CPU experiments use an ARM Cortex-A76 processor, while GPU experiments use an NVIDIA Jetson Orin Nano. These CPU/GPU experiments constitute our controlled performance comparison: \emph{HyperBeam} and all neural baselines are exported to ONNX and evaluated through the same ONNX Runtime deployment flow on the same target hardware, avoiding model-specific Python/PyTorch runtime overhead. Separately, we evaluate the accelerator-mapping capability of \emph{HyperBeam} by deploying its complete inference graph on the Qualcomm Snapdragon X Elite X1E78100 Hexagon NPU. \emph{HyperBeam} is exported to ONNX and compiled using the Qualcomm QNN backend through onnxruntime, onnxruntime\_qnn, and QAIRT 2.46.0.260424.
% The complete \emph{HyperBeam} batch-1 inference graph is executed on the NPU without CPU fallback. Latency is measured after warm-up, while throughput is measured with batch size 256. Reported latency excludes model initialization, graph compilation, data loading, and sensor acquisition and measures only execution of the deployed inference graph. Per-inference energy is estimated as $E=P_{\mathrm{nom}}\times t$, where $t$ is measured execution time and $P_{\mathrm{nom}}$ is nominal platform power. Energy estimates cover inference kernels only and exclude preprocessing, data loading, sensor acquisition, and board-level overhead.
CPU experiments use an ARM Cortex-A76, while GPU experiments use an NVIDIA Jetson Orin Nano. For this controlled comparison, \emph{HyperBeam} and all neural baselines are exported to ONNX and evaluated through the same ONNX Runtime flow. Separately, \emph{HyperBeam} is deployed on the Qualcomm Snapdragon X Elite Hexagon NPU using ONNX/QNN and QAIRT 2.46.0.260424, with the complete batch-1 graph executed without CPU fallback. Latency is measured after warm-up, throughput uses batch size 256, and reported latency excludes initialization, compilation, data loading, and sensor acquisition. Per-inference energy is estimated as $E=P_{\mathrm{nom}}t$ using nominal platform power and excludes preprocessing and board-level overhead.

\textbf{Hyperparameters and fault-injection setup.}
% Following prior beam-prediction work~\cite{polese2021deepbeam,sim2020deep,yeo2026deep}, we evaluate 16-, 32-, and 64-beam codebooks. \emph{HyperBeam} is evaluated with hyperspace dimensionalities from 1k to 10k, and the NPU implementation uses FP16 precision. Neural baselines are trained with cross-entropy loss and Adam, and reported accuracy values are averaged over 10 runs with different random seeds and weight initializations. To evaluate resilience to radiation-induced memory faults, we inject random single-event upsets (SEUs) into the stored model state using per-bit upset rates \(p\in\{10^{-6},10^{-5},10^{-4}\}\) upsets/bit-day~\cite{nasa1999}. Each fault-injection trial represents 24 hours of accumulated exposure before inference. For a model containing \(M_{\rm size}\) stored bits, the expected number of injected faults is therefore $\lambda=pM_{\rm size}.$ We sample the number and locations of bit flips independently for each trial and flip the corresponding bits in the raw binary representation of the stored model parameters or prototypes. Thus, faults may affect sign, exponent, or mantissa bits depending on the selected location. For example, the 132-KB FP32 HyperBeam representation contains approximately \(1.08\times10^6\) bits, corresponding to approximately 1.1, 10.8, and 108.1 expected bit flips after 24 hours at upset rates of \(10^{-6},10^{-5},10^{-4}\) upsets/bit-day, respectively. Each configuration is evaluated over 10 independent fault-injection trials and the resulting accuracy is averaged across trials.
Following prior work~\cite{polese2021deepbeam,sim2020deep,yeo2026deep}, we evaluate 16-, 32-, and 64-beam codebooks. \emph{HyperBeam} uses hyperspace dimensionalities from 1k to 10k, with FP16 for NPU deployment. Neural baselines use cross-entropy loss and Adam, and accuracy is averaged over 10 random initializations. For fault resilience, we inject random SEUs into stored model state at \(p\in\{10^{-6},10^{-5},10^{-4}\}\) upsets/bit-day~\cite{nasa1999}, assuming 24 hours of exposure. For \(M_{\rm size}\) stored bits, the expected number of faults is \(\lambda=pM_{\rm size}\). Bit locations are sampled independently and flipped in the raw parameter/prototype representation. For the 132-KB FP32 \emph{HyperBeam} model, this corresponds to approximately 1.1, 10.8, and 108.1 expected flips, respectively. Each configuration is averaged over 10 independent fault-injection trials.

\begin{figure}[tp]
  \centering
  \includegraphics[width=0.47\textwidth]{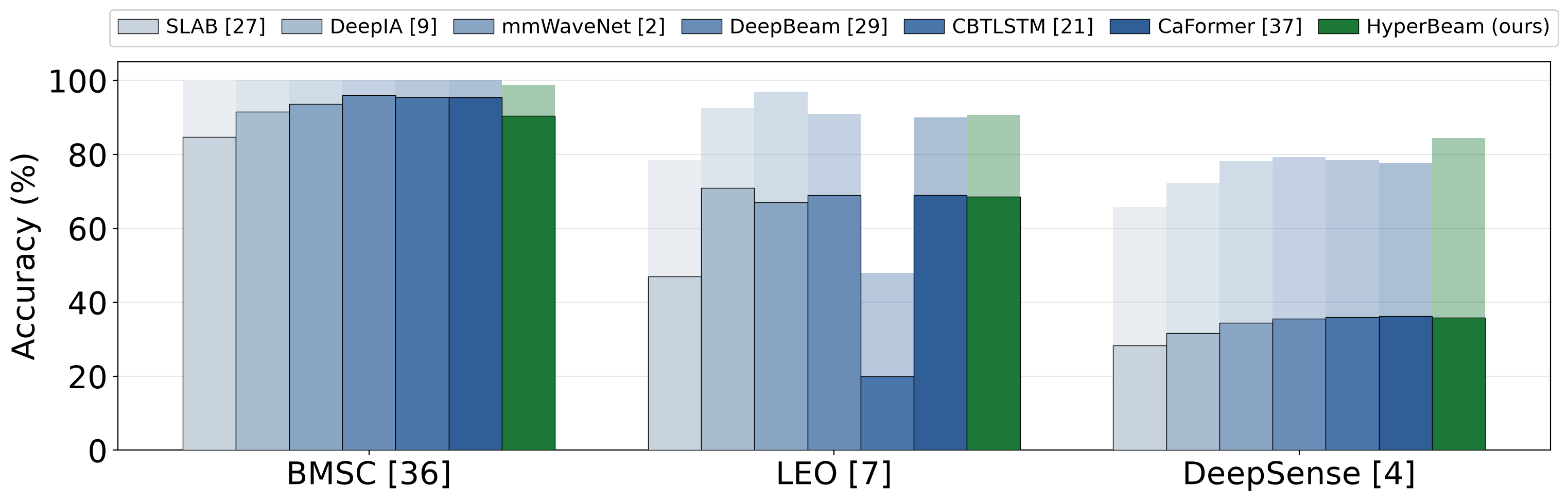}
  \vspace{-0.3cm}
  \caption{Beam-selection accuracy across BMSC, LEO, and DeepSense datasets. \emph{HyperBeam} achieves top-1 accuracy within 2\% of the strongest neural baseline while improving average top-5 accuracy by more than 1\%.}
  % \vspace{-0.3cm}
  \label{fig:accuracy}
\end{figure}

\begin{table}[tp]
\centering
\caption{HDC beam-selection accuracy and rate-loss evaluation on the BMSC dataset.}
\label{tab:rate_loss}
\small
\setlength{\tabcolsep}{3pt}
\begin{tabular}{lccc}
\hline
\textbf{Method} & \textbf{Top-1 [\%]} & \textbf{Top-5 [\%]} & \textbf{Rate Loss \textbf{[b/s/Hz]}}  \\
\hline

Random & 1.62 & 7.55 & 2.624 \\
SLAB~\cite{ortiz2024harnessing} & 84.65 & 99.94 & 0.329\\
DeepIA~\cite{cousik2021fast} & 91.47 & 100.00 & 0.144 \\
mmWaveNet~\cite{alkhateeb2018deep_learning_beamforming} & 93.56 & 100.00 & 0.092\\
DeepBeam~\cite{polese2021deepbeam} & 95.96 & 100.00 & 0.095  \\
CBTLSTM~\cite{ma2021deep} & 95.48 & 100.00 & 0.091\\
CaFormer~\cite{yeo2026deep} & 95.42 & 100.00 & 0.072 \\
\emph{HyperBeam} (ours) & 90.40 & 98.78 & 0.097 \\
\hline
\end{tabular}
\end{table}

\begin{figure}[tp]
  \centering
  \includegraphics[width=0.47\textwidth]{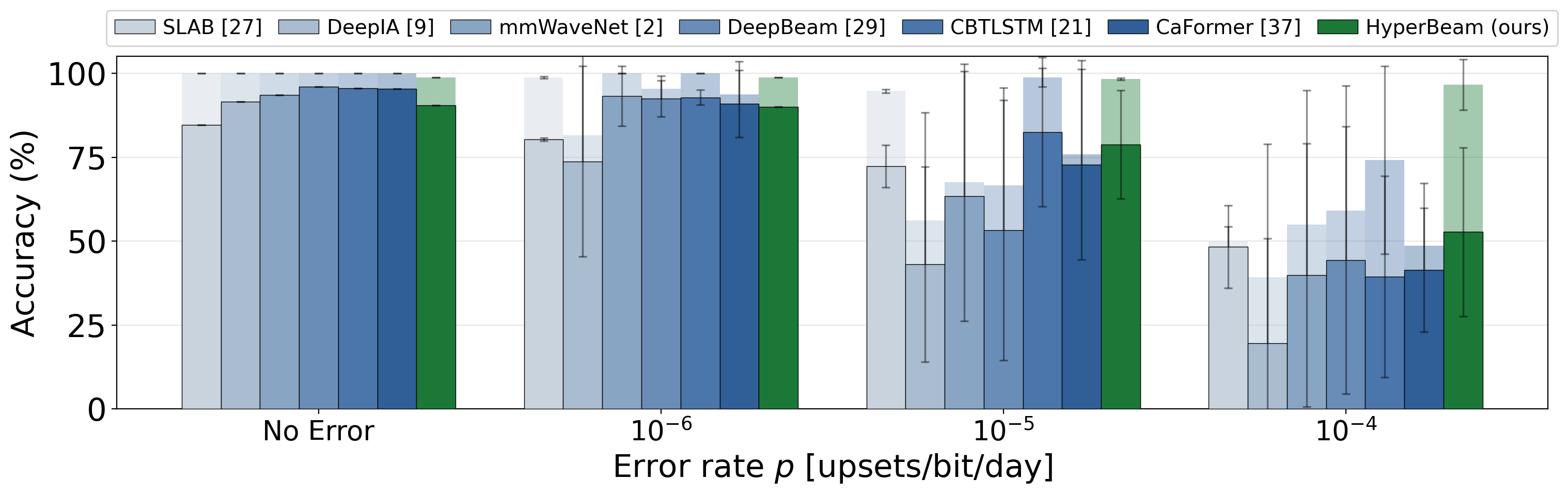}
  \vspace{-0.3cm}
  \caption{Resiliency under random single-event upsets on the BMSC dataset after a 24-hour exposure interval. The x-axis reports the per-bit upset rate in upsets/bit-day; faults accumulated over the 24-hour interval are injected into the stored model state before inference.}
  \vspace{-0.3cm}
  \label{fig:resiliency}
\end{figure}

\subsection{Experimental Results}

\begin{table*}[tp]
\centering
\vspace{-0.1cm}
\caption{Memory, latency, and throughput comparison against prior work.}
\label{tab:performance}
\vspace{-0.2cm}
\begin{tabular}{lccccccc}
\toprule

Method & SLAB~\cite{ortiz2024harnessing} & DeepIA~\cite{cousik2021fast} & mmWaveNet~\cite{alkhateeb2018deep_learning_beamforming} & DeepBeam~\cite{polese2021deepbeam} & CBTLSTM~\cite{ma2021deep} & CaFormer~\cite{yeo2026deep} & \emph{HyperBeam} (ours)\\
\midrule
Architecture &  MLP & MLP & CNN & CNN & LSTM & Transformer & HDC \\
\midrule
Memory &  5 KB & 345 KB & 200 KB & 99 KB & 3156 KB & 828 KB & 132 KB \\
\midrule
\multicolumn{8}{c}{\textbf{Beamforming latency [ms]}} \\
\midrule
ARM Cortex A76  & 34.3 & 72.78 & 25.42 & 22.80 & 206.06 & 165.45 & 0.18 \\
Jetson Orin Nano  & 22.35 & 1.20 & 26.64 & 15.54 & 35.33 & 105.93 & 0.043 \\
% NPU & - & - & - & - & - & - & 0.053 \\

\midrule
\multicolumn{8}{c}{\textbf{Inference/Training throughput [sample/ms]}} \\
\midrule
CPU  & 4 / 47 & 3 / 27 & 2 / 35 & 4 / 52 & 1 / 3 & 1 / 11 & 11 / 12 \\
GPU  & 13 / 100 & 9 / 41 & 9 /111 & 15 / 166 & 10 / 52 & 4 / 1 & 125 / 4,347 \\
% NPU & - & - & - & - & - & - & 98,893 / 112,579 \\

\bottomrule
\end{tabular}
\vspace{-0.3cm}
\end{table*}

\textbf{Beamforming accuracy and rate loss.}
Figure~\ref{fig:accuracy} compares the beam-selection accuracy of \emph{HyperBeam} with the considered neural baselines. Across the three considered datasets evaluated on the most challenging 64-beam codebook, \emph{HyperBeam} achieves the third-best average top-1 accuracy and the second-best average top-5 accuracy. Compared with CaFormer, which is the most accurate baseline on average, \emph{HyperBeam} remains within 2\% in top-1 accuracy while improving top-5 accuracy by slightly more than 1\%. This behavior is consistent with the similarity-based nature of HDC inference: even when the highest-scoring prototype does not match the target label, the correct or near-optimal beam often remains among the top-ranked candidates. We also observe that \emph{HyperBeam} provides stable accuracy across all datasets, whereas some neural baselines are more dataset-dependent; for example, CBTLSTM performs well on two benchmarks but degrades significantly on the LEO dataset. 

Table~\ref{tab:rate_loss} complements the accuracy analysis by quantifying the physical impact of incorrect beam selections in terms of achievable spectral efficiency. Despite occasional beam-index misclassifications, \emph{HyperBeam} incurs an average rate loss of only 0.097~b/s/Hz, which is in line with the most accurate NN baselines, indicating that many incorrect predictions select codebook entries with beamforming gains close to that of the optimal beam. This confirms that classification accuracy alone can overstate the practical impact of prediction errors, since neighboring or alternative beams may provide comparable communication performance.

\textbf{Error resiliency.}
Figure~\ref{fig:resiliency} evaluates the robustness of \emph{HyperBeam} and the neural baselines after a simulated 24-hour accumulation of random SEUs in their stored model state. At \(10^{-6}\), \(10^{-5}\), and \(10^{-4}\) upsets/bit-day, the expected number of faults scales with each model’s stored state according to \(\lambda=pM_{\rm size}\). \emph{HyperBeam} is consistently the most resilient method, maintaining higher top-1 and top-5 accuracy than most baselines at the two highest upset rates, $10^{-5}$ and $10^{-4}$ upsets/bit-day. Across the three evaluated rates, \emph{HyperBeam} limits top-1(top-5) accuracy degradation to 0.37\%(0.1\%), 11.5\%(0.4\%), and 37.7\%(2.1\%), respectively. In contrast, the neural baselines lose 5.5\%(5.1\%), 28.2\%(23.4\%), and 53.9\%(45.7\%) on average. This resilience follows from the distributed nature of HDC representations. In \emph{HyperBeam}, each beam prototype is represented by a high-dimensional vector, so a small number of bit flips perturbs the query--prototype similarity gradually rather than corrupting a localized parameter with large downstream influence. Neural models, instead, store information in layer-dependent weights and activations; faults in earlier or highly reused parameters can propagate through subsequent layers and amplify their effect on the final beam decision. These results support the use of HDC as a fault-tolerant beam-inference substrate for LEO and other radiation-prone edge platforms.

\textbf{Memory footprint.}
Table~\ref{tab:performance} reports the model memory requirements of \emph{HyperBeam} and the considered baselines. For a fair comparison, the table assumes FP32 precision for all methods. However, our NPU implementation of \emph{HyperBeam} uses FP16, meaning that its deployed memory footprint is approximately half of the value reported in the table. Most models require tens to hundreds of kilobytes, with the exception of the LSTM-based baseline, which exceeds 3~MB. \emph{HyperBeam} requires only 132~KB under the FP32 assumption, making it 23.9$\times$ smaller than CBTLSTM and 6.3$\times$ smaller than CaFormer, the two most accurate neural baselines. This compact prototype-based representation reduces storage pressure and is well suited to memory-constrained edge platforms.

\textbf{Beamforming latency and throughput.}
Table~\ref{tab:performance} also reports latency and throughput on the BMSC dataset. \emph{HyperBeam} and all neural baselines are exported to ONNX and executed through the same ONNX Runtime deployment flow on the same ARM CPU and Jetson GPU. Consequently, the reported CPU/GPU latency and throughput differences primarily reflect differences in model computation rather than differences in high-level software frameworks or target hardware.
Under this common deployment flow, \emph{HyperBeam} reduces inference latency by 28--2,465$\times$ compared with the considered neural baselines. On the ARM Cortex-A76 CPU, \emph{HyperBeam} performs beam selection in 0.18~ms, while on the Jetson Orin Nano GPU it reaches 0.043~ms. These gains arise from the structure of HDC inference, which replaces multi-layer neural execution with highly parallel Fourier encoding, vector dot products for similarity computation, and prototype lookup.
\emph{HyperBeam} also improves  throughput. On the Jetson Orin Nano GPU, it reaches 125 samples/ms, compared with 15 samples/ms for the fastest neural baseline. Training throughput shows an even larger advantage because \emph{HyperBeam} does not require backpropagation. Instead of storing activations, computing gradients, and updating model parameters, \emph{HyperBeam} training only performs prototype additions and subtractions. Hence, \emph{HyperBeam} reaches 4,347 training samples/ms on the GPU, a 26$\times$ improvement over the fastest neural baseline.

% \textbf{Beamforming latency and throughput.}
% Table~\ref{tab:performance} also reports latency and throughput on the BMSC dataset. Beamforming latency is a critical metric for NextG systems, where beam decisions must be updated under tight timing constraints. \emph{HyperBeam} reduces inference latency by 28--2465$\times$ compared with the neural baselines across the evaluated CPU and GPU platforms. On the ARM Cortex-A76 CPU, \emph{HyperBeam} performs beam selection in 0.18~ms, while on the Jetson Orin Nano GPU it reaches 0.043~ms. These gains arise from the structure of HDC inference, which replaces multi-layer neural execution with Fourier encoding, vector similarity computation, and prototype lookup.

% \emph{HyperBeam} also improves inference throughput, especially on the edge GPU, where it reaches 125 samples/ms compared with 15 samples/ms for the fastest baseline. Training throughput shows an even larger advantage on the GPU: \emph{HyperBeam} reaches 4347 samples/ms, corresponding to a 26$\times$ improvement over the fastest neural baseline. This training gain is due to the absence of backpropagation. Instead of computing gradients and updating many network parameters, \emph{HyperBeam} training only performs prototype additions and subtractions, making it suitable for lightweight on-device adaptation.

\textbf{NPU Mapping and Deployment.}
The CPU/GPU results above provide the controlled comparison between \emph{HyperBeam} and the neural baselines. We additionally evaluate whether \emph{HyperBeam} can be mapped efficiently to a commercial inference-oriented accelerator. The complete \emph{HyperBeam} inference graph is compiled through ONNX Runtime and the Qualcomm QNN backend and executed on the Snapdragon X Elite Hexagon NPU without CPU fallback. The NPU performs a complete beam-selection inference in 53~µs, close to the 43~µs measured for \emph{HyperBeam} itself on the Jetson Orin Nano GPU. This experiment is intended as a deployment study to demonstrate that the regular matrix-vector and element-wise operations underlying HDC can be directly expressed using a commercial NPU execution stack. Such compatibility is particularly relevant for edge radio and on-board platforms where dedicated low-power inference accelerators is preferable to GPU-class HW.

\begin{figure}[tp]
  \centering
  \includegraphics[width=0.47\textwidth]{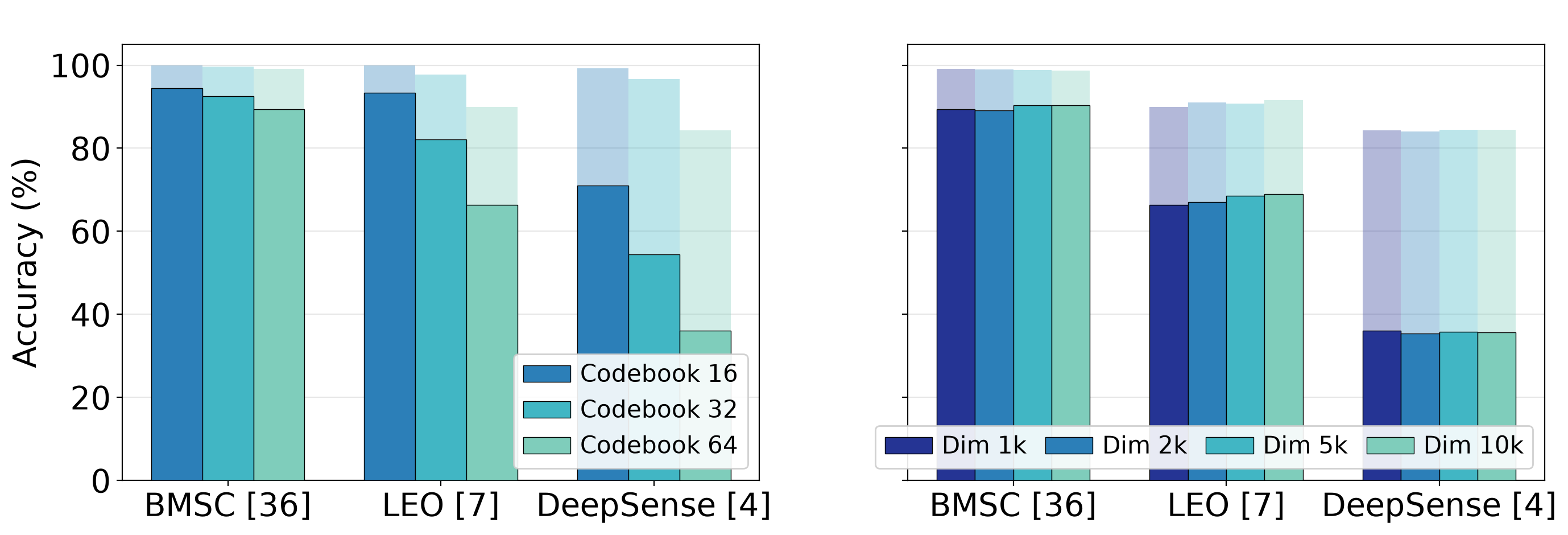}
  \vspace{-0.2cm}
  \caption{Ablation of \emph{HyperBeam} showing top-1 and top-5 beamforming accuracy with respect to codebook size and hyperspace dimensionality.}
  \vspace{-0.3cm}
  \label{fig:ablation}
\end{figure}

\textbf{Dimensionality and scalability.}
Figure~\ref{fig:ablation}(left) shows how \emph{HyperBeam} scales with beamforming complexity. Moving from a 16-beam to a 64-beam codebook increases the classification space by 4$\times$. The resulting top-1 degradation is dataset-dependent: BMSC shows a limited drop of approximately 5\%, while LEO and DeepSense show larger reductions of approximately 20--30\%. In contrast, top-5 accuracy is more stable across codebook sizes. This suggests that, as the beam-selection problem becomes more difficult, \emph{HyperBeam} often still ranks the correct or a near-optimal beam among the best candidates. Such behavior is valuable for practical beam management, where a short ranked list can be used for fast refinement or fallback without requiring exhaustive beam sweeping.
Figure~\ref{fig:ablation}(right) evaluates the sensitivity of \emph{HyperBeam} to hyperspace dimensionality and codebook size. Reducing the hypervector dimensionality from 10k to 1k causes only a small accuracy loss: top-1 accuracy decreases by 1.1\%, while top-5 accuracy decreases by only 0.1\%. This indicates that \emph{HyperBeam} does not require very large hyperspaces to achieve competitive beamforming quality, enabling additional reductions in memory footprint, compute cost, and NPU execution time.

\section{Conclusions}
This paper presented \emph{HyperBeam}, an HDC framework for digital codebook beamforming in NextG terrestrial and non-terrestrial networks. \emph{HyperBeam} combines Fourier feature encoding with prototype-based associative search to replace dense neural inference. It achieves top-1 accuracy within 2\% of the strongest deep-learning baseline while improving average top-5 accuracy by more than 1\%. It requires 132~KB of memory and reduces CPU/GPU latency by 28–2,465$\times$ under a common ONNX Runtime flow. \emph{HyperBeam} maps its complete inference graph to the Qualcomm Hexagon NPU through ONNX/QNN, achieving 53~µs latency and demonstrating efficient deployment of HDC on commercial edge accelerators.

\section{Acknowledgments}
This work was supported in part by PRISM and CoCoSys, centers in JUMP 2.0, an SRC program sponsored by DARPA,  DOE/SC DeCoDe  \#84245 led by PNNL, part of MEERCAT, and NSF grant \#2112665, \#2211386, \#2052809, and \#2112167. The authors thank Qualcomm Technologies, Inc. for providing the Qualcomm Hexagon hardware used to implement and evaluate \emph{HyperBeam}.

\bibliographystyle{IEEEtran}
\bibliography{reference}

@misc{3gpp_ntn_overview,
  author       = {{3GPP}},
  title        = {{Non-Terrestrial Networks (NTN)}},
  howpublished = {Online},
  year         = {2024},
  url          = {https://www.3gpp.org/technologies/ntn-overview},
  note         = {Accessed: 2026-06-03}
}

@techreport{itu_imt2030,
  author      = {{International Telecommunication Union}},
  title       = {{Framework and overall objectives of the future development of IMT for 2030 and beyond}},
  institution = {{ITU-R}},
  type        = {Recommendation},
  number      = {M.2160-0},
  year        = {2023},
  month       = nov,
  url         = {https://www.itu.int/rec/R-REC-M.2160-0-202311-I/en}
}

@article{martinez2025beam_hopping,
  author  = {Mart{\'i}nez Zamacola, Samuel and Mart{\'i}nez Rodr{\'i}guez-Osorio, Ram{\'o}n and Salas-Natera, Miguel A.},
  title   = {{Joint satellite platform and constellation sizing for instantaneous beam-hopping in 5G/6G Non-Terrestrial Networks}},
  journal = {Computer Networks},
  volume  = {257},
  pages   = {110942},
  year    = {2025},
  doi     = {10.1016/j.comnet.2024.110942},
  url     = {https://www.sciencedirect.com/science/article/pii/S1389128624007746}
}

@article{ma2021deep_learning_beam_management,
  author  = {Ma, Ke and Wang, Zhaocheng and Tian, Wenqiang and Chen, Sheng and Hanzo, Lajos},
  title   = {{Deep Learning for Beam-Management: State-of-the-Art, Opportunities and Challenges}},
  journal = {IEEE Wireless Communications},
  year    = {2022},
  note    = {Early version available as arXiv:2111.11177},
  url     = {https://arxiv.org/abs/2111.11177}
}

@article{alkhateeb2018deep_learning_beamforming,
  author  = {Alkhateeb, Ahmed and Alex, Sam and Varkey, Paul and Li, Ying and Qu, Qi and Tujkovic, Djordje},
  title   = {{Deep Learning Coordinated Beamforming for Highly-Mobile Millimeter Wave Systems}},
  journal = {IEEE Access},
  volume  = {6},
  pages   = {37328--37348},
  year    = {2018},
  doi     = {10.1109/ACCESS.2018.2850226},
  url     = {https://arxiv.org/abs/1804.10334}
}

@inproceedings{myers2019deep_learning_beam_alignment,
  author    = {Myers, Nitin Jonathan and Wang, Yuyang and Gonz{\'a}lez-Prelcic, Nuria and Heath, Robert W.},
  title     = {{Deep Learning-Based Beam Alignment in mmWave Vehicular Networks}},
  booktitle = {Proceedings of the IEEE International Conference on Acoustics, Speech and Signal Processing},
  series    = {ICASSP},
  year      = {2020},
  pages     = {8569--8573},
  doi       = {10.1109/ICASSP40776.2020.9053692},
  url       = {https://arxiv.org/abs/1910.11402}
}

@ARTICLE{9349624,
  author={Jiang, Wei and Han, Bin and Habibi, Mohammad Asif and Schotten, Hans Dieter},
  journal={IEEE Open Journal of the Communications Society}, 
  title={The Road Towards 6G: A Comprehensive Survey}, 
  year={2021},
  volume={2},
  number={},
  pages={334-366},
  doi={10.1109/OJCOMS.2021.3057679}}

@article{ammar2024depth,
  title={An in-depth survey on virtualization technologies in 6G integrated terrestrial and non-terrestrial networks},
  author={Ammar, Sahar and Lau, Chun Pong and Shihada, Basem},
  journal={IEEE Open Journal of the Communications Society},
  volume={5},
  pages={3690--3734},
  year={2024},
  publisher={IEEE}
}

@article{feng2023deterministic,
  title={Deterministic beamforming for unmanned aerial vehicle array},
  author={Feng, Lifang and Huang, Lei and Li, Qiang and Chen, Mingyang},
  journal={IEEE Transactions on Vehicular Technology},
  volume={72},
  number={5},
  pages={6783--6788},
  year={2023},
  publisher={IEEE}
}

@article{ji2025reconfigurable,
  title={Reconfigurable codebook-based beamforming for RDARS-aided mmWave MU-MIMO systems},
  author={Ji, Chengwang and Xue, Qing and Lu, Haiquan and Wang, Jintao and Peng, Qiaoyan and Ma, Shaodan and Zhang, Wei},
  journal={IEEE Transactions on Wireless Communications},
  volume={25},
  pages={8417--8433},
  year={2025},
  publisher={IEEE}
}

@article{meng2025joint,
  title={Joint beamforming and dynamic beam hopping based on MAPPO for LEO satellite communication system},
  author={Meng, Meng and Hu, Bo and Chen, Shanzhi and Kang, Shaoli},
  journal={IEEE Wireless Communications Letters},
  year={2025},
  publisher={IEEE}
}

@article{karunaratne2020memory,
  title={In-memory hyperdimensional computing},
  author={Karunaratne, Geethan and Le Gallo, Manuel and Cherubini, Giovanni and Benini, Luca and Rahimi, Abbas and Sebastian, Abu},
  journal={Nature Electronics},
  volume={3},
  number={6},
  pages={327--337},
  year={2020},
  publisher={Nature Publishing Group UK London}
}

@article{kim2025multibeam,
  title={Multibeam satellite communications with massive MIMO: Asymptotic performance analysis and design insights},
  author={Kim, Seyong and Choi, Jinseok and Shin, Wonjae and Lee, Namyoon and Park, Jeonghun},
  journal={IEEE Transactions on Wireless Communications},
  year={2025},
  publisher={IEEE}
}

@inproceedings{momani2025beam,
  title={Beam update rate analysis for low-complexity hybrid beamforming in LEO satellites},
  author={Momani, Mohammad and Delamotte, Thomas and Knopp, Andreas},
  booktitle={2025 12th Advanced Satellite Multimedia Systems Conference and the 18th Signal Processing for Space Communications Workshop (ASMS/SPSC)},
  pages={1--6},
  year={2025},
  organization={IEEE}
}

@article{shi2023angle,
  title={Angle-based multicast analog beamforming with low resolution phase shifters for LEO satellite communications},
  author={Shi, Tong and Liu, Rongke and Sun, Shaohui and Kang, Shaoli and Zheng, Yadan},
  journal={IEEE Communications Letters},
  volume={28},
  number={2},
  pages={352--356},
  year={2023},
  publisher={IEEE}
}

@inproceedings{palacios2022dynamic,
  title={A dynamic codebook design for analog beamforming in MIMO LEO satellite communications},
  author={Palacios, Joan and Gonz{\'a}lez-Prelcic, Nuria and Mosquera, Carlos and Shimizu, Takayuki},
  booktitle={ICC 2022-IEEE International Conference on Communications},
  pages={1--6},
  year={2022},
  organization={IEEE}
}

@inproceedings{kim2018efficient,
  title={Efficient human activity recognition using hyperdimensional computing},
  author={Kim, Yeseong and Imani, Mohsen and Rosing, Tajana S},
  booktitle={Proceedings of the 8th International Conference on the Internet of Things},
  pages={1--6},
  year={2018}
}

@inproceedings{imani2018hdna,
  title={Hdna: Energy-efficient dna sequencing using hyperdimensional computing},
  author={Imani, Mohsen and Nassar, Tarek and Rahimi, Abbas and Rosing, Tajana},
  booktitle={2018 IEEE EMBS International Conference on Biomedical \& Health Informatics (BHI)},
  pages={271--274},
  year={2018},
  organization={IEEE}
}

@article{ponzina2024glucosehd,
  title={Glucosehd: Predicting glucose levels using hyperdimensional computing},
  author={Ponzina, Flavio and Gomez, Mialyssa and Xu, Congge and Rosing, Tajana {\v{S}}imuni{\'c}},
  journal={IEEE Design \& Test},
  volume={42},
  number={2},
  pages={17--24},
  year={2024},
  publisher={IEEE}
}

@article{thomas2021theoretical,
  title={A theoretical perspective on hyperdimensional computing},
  author={Thomas, Anthony and Dasgupta, Sanjoy and Rosing, Tajana},
  journal={Journal of Artificial Intelligence Research},
  volume={72},
  pages={215--249},
  year={2021}
}

@inproceedings{hernandez2021onlinehd,
  title={Onlinehd: Robust, efficient, and single-pass online learning using hyperdimensional system},
  author={Hern{\'a}ndez-Cano, Alejandro and Matsumoto, Namiko and Ping, Eric and Imani, Mohsen},
  booktitle={2021 Design, Automation \& Test in Europe Conference \& Exhibition (DATE)},
  pages={56--61},
  year={2021},
  organization={IEEE}
}

@ARTICLE{9121328,
  author={Alrabeiah, Muhammad and Alkhateeb, Ahmed},
  journal={IEEE Transactions on Communications}, 
  title={Deep Learning for mmWave Beam and Blockage Prediction Using Sub-6 GHz Channels}, 
  year={2020},
  volume={68},
  number={9},
  pages={5504-5518},
  doi={10.1109/TCOMM.2020.3003670}}

@article{sim2020deep,
  title={Deep learning-based mmWave beam selection for 5G NR/6G with sub-6 GHz channel information: Algorithms and prototype validation},
  author={Sim, Min Soo and Lim, Yeon-Geun and Park, Sang Hyun and Dai, Linglong and Chae, Chan-Byoung},
  journal={IEEE Access},
  volume={8},
  pages={51634--51646},
  year={2020},
  publisher={IEEE}
}

@article{echigo2021deep,
  title={A deep learning-based low overhead beam selection in mmWave communications},
  author={Echigo, Haruhi and Cao, Yuwen and Bouazizi, Mondher and Ohtsuki, Tomoaki},
  journal={IEEE Transactions on Vehicular Technology},
  volume={70},
  number={1},
  pages={682--691},
  year={2021},
  publisher={IEEE}
}

@inproceedings{polese2021deepbeam,
  title={DeepBeam: Deep waveform learning for coordination-free beam management in mmWave networks},
  author={Polese, Michele and Restuccia, Francesco and Melodia, Tommaso},
  booktitle={Proceedings of the Twenty-second International Symposium on Theory, Algorithmic Foundations, and Protocol Design for Mobile Networks and Mobile Computing},
  pages={61--70},
  year={2021}
}

@article{heng2022learning,
  title={Learning site-specific probing beams for fast mmWave beam alignment},
  author={Heng, Yuqiang and Mo, Jianhua and Andrews, Jeffrey G},
  journal={IEEE Transactions on Wireless Communications},
  volume={21},
  number={8},
  pages={5785--5800},
  year={2022},
  publisher={IEEE}
}

@article{alrabeiah2022neural,
  title={Neural networks based beam codebooks: Learning mmWave massive MIMO beams that adapt to deployment and hardware},
  author={Alrabeiah, Muhammad and Zhang, Yu and Alkhateeb, Ahmed},
  journal={IEEE Transactions on Communications},
  volume={70},
  number={6},
  pages={3818--3833},
  year={2022},
  publisher={IEEE}
}

@article{zhang2021reinforcement,
  title={Reinforcement learning of beam codebooks in millimeter wave and terahertz MIMO systems},
  author={Zhang, Yu and Alrabeiah, Muhammad and Alkhateeb, Ahmed},
  journal={IEEE Transactions on Communications},
  volume={70},
  number={2},
  pages={904--919},
  year={2021},
  publisher={IEEE}
}

@article{series2015imt,
  title={IMT Vision--Framework and overall objectives of the future development of IMT for 2020 and beyond},
  author={Series, M},
  journal={Recommendation ITU},
  volume={2083},
  number={0},
  pages={1--21},
  year={2015},
  publisher={Electronic Publication Geneva, Switzerland}
}

@article{ma2021deep,
  title={Deep learning assisted calibrated beam training for millimeter-wave communication systems},
  author={Ma, Ke and He, Dongxuan and Sun, Hancun and Wang, Zhaocheng and Chen, Sheng},
  journal={IEEE Transactions on Communications},
  volume={69},
  number={10},
  pages={6706--6721},
  year={2021},
  publisher={IEEE}
}

@inproceedings{cousik2021fast,
  title={Fast initial access with deep learning for beam prediction in 5G mmWave networks},
  author={Cousik, Tarun S and Shah, Vijay K and Reed, Jeffrey H and Erpek, Tugba and Sagduyu, Yalin E},
  booktitle={MILCOM 2021-2021 IEEE Military Communications Conference (MILCOM)},
  pages={664--669},
  year={2021},
  organization={IEEE}
}

@article{yeo2026deep,
  title={Deep learning-based multimodal beam tracking for unmanned aerial vehicle communication},
  author={Yeo, Yerin and Kim, Junghyun and You, Dukhyun and Lee, Junhwan},
  journal={ETRI Journal},
  year={2026},
  publisher={Wiley Online Library}
}

@inproceedings{ortiz2024harnessing,
  title={Harnessing supervised learning for adaptive beamforming in multibeam satellite systems},
  author={Ortiz, Flor and Vasquez-Peralvo, Juan A and Querol, Jorge and Lagunas, Eva and Rios, Jorge L Gonz{\'a}lez and Garces, Luis and Monzon-Baeza, Victor and Chatzinotas, Symeon},
  booktitle={2024 IEEE International Conference on Machine Learning for Communication and Networking (ICMLCN)},
  pages={386--392},
  year={2024},
  organization={IEEE}
}

@article{roy2023going,
  title={Going beyond RF: A survey on how AI-enabled multimodal beamforming will shape the NextG standard},
  author={Roy, Debashri and Salehi, Batool and Banou, Stella and Mohanti, Subhramoy and Reus-Muns, Guillem and Belgiovine, Mauro and Ganesh, Prashant and Dick, Chris and Chowdhury, Kaushik},
  journal={Computer Networks},
  volume={228},
  pages={109729},
  year={2023},
  publisher={Elsevier}
}

@inproceedings{alsenwi2023cvar,
  title={CVaR-based robust beamforming framework for massive MIMO LEO satellite communications},
  author={Alsenwi, Madyan and Lagunas, Eva and Al-Hraishawi, Hayder and Chatzinotas, Symeon},
  booktitle={GLOBECOM 2023-2023 IEEE Global Communications Conference},
  pages={3953--3958},
  year={2023},
  organization={IEEE}
}

@article{vasquez2023flexible,
  title={Flexible beamforming for direct radiating arrays in satellite communications},
  author={V{\'a}squez-Peralvo, Juan Andr{\'e}s and Querol, Jorge and Ort{\'\i}z, Flor and Rios, Jorge Luis Gonz{\'a}lez and Lagunas, Eva and Baeza, Victor Monzon and Fontanesi, Gianluca and Garc{\'e}s-Socorr{\'a}s, Luis Manuel and Duncan, Juan Carlos Merlano and Chatzinotas, Symeon},
  journal={IEEE Access},
  volume={11},
  pages={79684--79696},
  year={2023},
  publisher={IEEE}
}

@Article{DeepSense,
author={Alkhateeb, Ahmed and Charan, Gouranga and Osman, Tawfik and Hredzak, Andrew and Morais, Joao and Demirhan, Umut and Srinivas, Nikhil},
title={DeepSense 6G: A Large-Scale Real-World Multi-Modal Sensing and Communication Dataset},
journal={IEEE Communications Magazine},
year={2023},
publisher={IEEE}}

@online{nasa1999,
    title={Space Radiation Effects on Electronic Components in Low-Earth Orbit. LLIS lesson 824}, 
    author={Michael Bell},
    year={2009},
    url={https://llis.nasa.gov/lesson/824}
}

\end{document}